\PassOptionsToPackage{table}{xcolor}
\documentclass[letterpaper]{viocean}
\usepackage{amsmath,amssymb}
\usepackage{makecell}
\usepackage{wrapfig}
\usepackage{needspace}
\usepackage{algorithm,algpseudocode}
\newcolumntype{L}[1]{>{\raggedright\arraybackslash}p{#1}}
\newcolumntype{C}[1]{>{\centering\arraybackslash}p{#1}}
\newcommand{\twoval}[2]{#1/#2}
\definecolor{oursrow}{HTML}{EAF5F1}

\title{HCG-MoE: A Harsanyi Coalition Game Framework for Multimodal Sentiment Analysis}
\author[1]{Zhe Li}
\author[1,*]{Wei Liu}
\author[1]{Yongyi Wan}
\author[1]{Hao Yan}
\author[2]{Yanpeng Sun}
\author[1,*]{Wei Tang}
\affiliation[1]{College of Information and Artificial Intelligence, Yangzhou University\\\textsuperscript{2}IMPL, Singapore University of Technology and Design (SUTD)}

\abstract{Multimodal sentiment analysis requires modeling not only individual language, acoustic, and visual cues, but also their interactions. Existing fusion models often compress these cues into a single representation, making it difficult to inspect whether a prediction is supported by unimodal evidence, pairwise relations, or tri-modal context. We propose HCG-MoE, a Harsanyi coalition-guided mixture-of-experts framework that treats modalities as players in a learned coalition game. HCG-MoE estimates coalition values using order-aware experts and derives an exact coalition-wise decomposition through M\"obius inversion. Sign-aware dividend calibration uses coalition features and the full multimodal context to adjust each dividend's magnitude while preserving its sign. Experiments on three benchmarks demonstrate strong fine-grained sentiment classification performance while maintaining competitive results on regression and binary classification. Ablation studies validate the effectiveness of the proposed components.}

\checkdata[* Corresponding Authors]{Wei Liu and Wei Tang}
\checkdata[Contact Emails]{\email{DX120250119@stu.yzu.edu.cn}, \email{weiliu@yzu.edu.cn}, \email{wei.tang@yzu.edu.cn}}
\checkdata[Code]{\url{https://github.com/lz0513/HCG-MoE}}
\hypersetup{
  pdftitle={HCG-MoE: A Harsanyi Coalition Game Framework for Multimodal Sentiment Analysis},
  pdfauthor={Zhe Li, Wei Liu, Yongyi Wan, Hao Yan, Yanpeng Sun, Wei Tang}
}

\begin{document}
\maketitle
\begingroup
\renewcommand{\thefootnote}{}
\footnotetext{Copyright \copyright{} 2027, Association for the Advancement of Artificial Intelligence (www.aaai.org). All rights reserved.}
\endgroup

\vspace{-5pt}

\section{Introduction}

Multimodal sentiment analysis (MSA) infers sentiment polarity and intensity from language, acoustic, and visual cues, supporting opinion mining, social media analysis, and human-centered dialogue \cite{poria2017review,soleymani2017survey,gandhi2023systematic}. Consider the remark ``This is great.'' Depending on the speaker's tone, it can convey mild approval or genuine enthusiasm. A cold tone and a frown can even make the same words sound sarcastic.

To capture such shifts in meaning, many MSA models learn joint representations through tensor fusion \cite{zadeh2017tfn,liu2018lmf} or cross-modal attention \cite{tsai2019mult}. Related work examines which cues to retain from each modality \cite{hazarika2020misa,yu2021selfmm,han2021mmim}, how to filter them during fusion \cite{huang2025dib,dashfusion2025}, and how to balance learning across modalities \cite{he2026ebmc}. More recently, \citet{wen2026omnimsa} have shown that sentiment can also be predicted directly from the hidden states of an omni-modal language model.

\begin{wrapfigure}{r}{0.48\linewidth}\centering
\includegraphics[width=\linewidth]{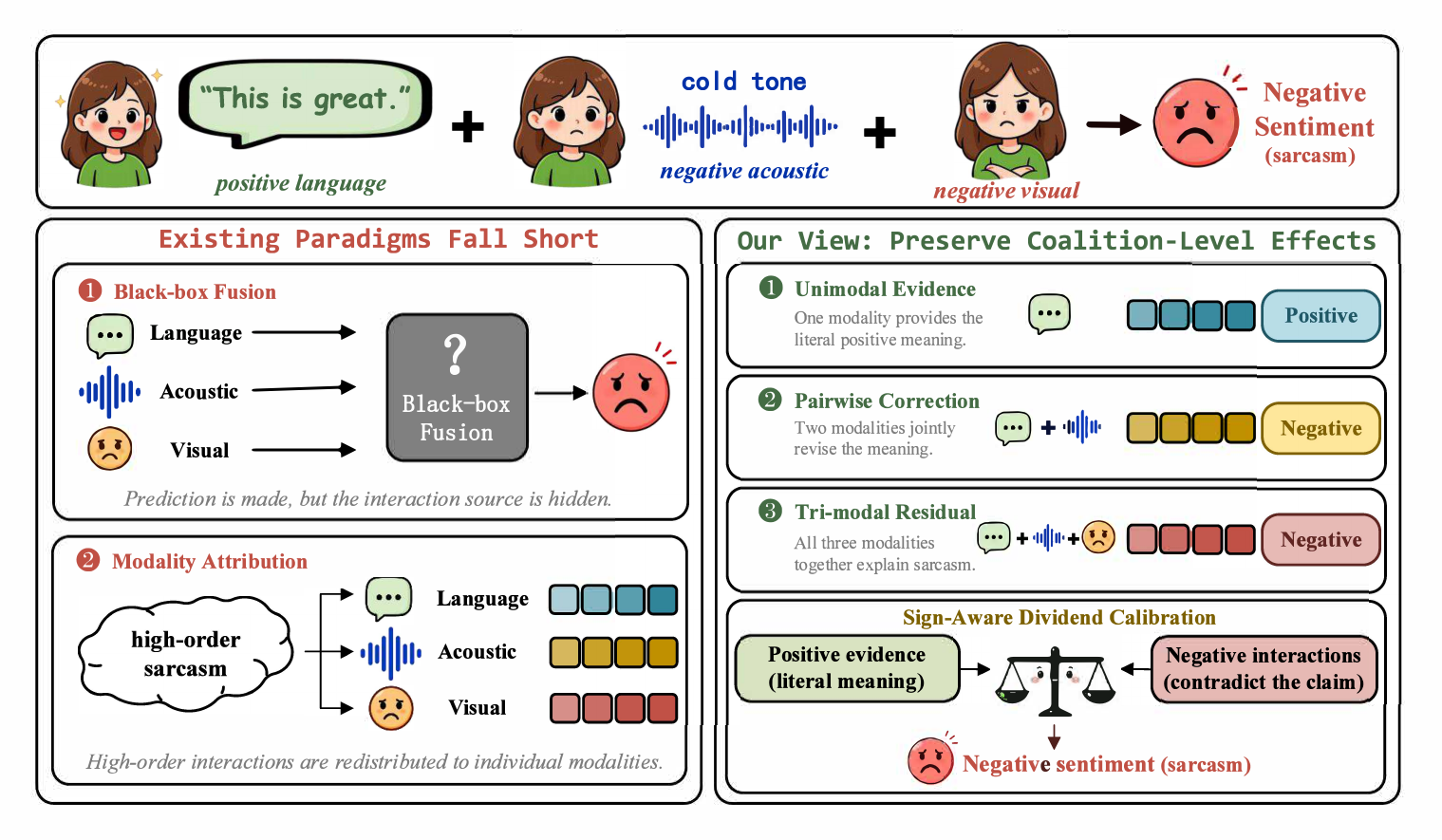}
	\caption{HCG-MoE separates unimodal, pairwise, and tri-modal effects and adjusts the magnitude of each Harsanyi dividend in context while preserving its sign.}
	\label{fig:motivation}
\end{wrapfigure}

Regardless of how a model combines these cues, its final score alone cannot distinguish their individual and joint effects. In Fig.~\ref{fig:motivation}, for example, a negative score could reflect the cold tone itself, its contrast with the words of praise, or the sarcasm conveyed by all three cues together. \emph{How is the evidence underlying a sentiment prediction distributed across individual modalities and their combinations?}

Suppose the words and tone suggest mild approval, and adding a skeptical facial expression moves the estimate toward neutral. The change can include a visual contribution, pairwise interactions involving the expression, and a residual specific to the three-way combination. Comparing sentiment estimates across the modality subsets lets us separate these effects in the model.
\newpage

For these comparisons to be meaningful, the estimates from different subsets must refer to the same sentiment target. A score from the words alone and a score from the words and tone together can then be compared on a common scale. Organizing these estimates by subset lets us ask how the score changes as cues are added and which part of that change comes from the combination.

A cooperative game provides a value function for these comparisons. We treat each modality as a player and define a coalition's value as the sentiment estimate from that subset. Shapley values allocate shares of interaction effects to the individual players \cite{shapley1953value,lundberg2017shap}. Harsanyi dividends retain a term for each coalition, capturing the residual after accounting for its sub-coalitions. M\"obius inversion recovers these terms exactly for a fixed value function \cite{harsanyi1963bargaining,grabisch2016setfunctions}. Recent work uses these terms to analyze interactions learned by neural networks \cite{chen2023harsanyinet,liu2023conceptdifficulty,zhou2024gameinteractions}.

We instantiate this game in \textbf{HCG-MoE}, a Harsanyi coalition-guided mixture-of-experts framework. Unimodal, pairwise, and tri-modal coalitions draw on different combinations of cues, so HCG-MoE uses a separate expert bank to estimate coalition values at each order. The resulting Harsanyi dividends can contribute in opposite directions within an utterance. To let the influence of each dividend vary with the other cues, sign-aware dividend calibration (SDC) adjusts its magnitude using the coalition representation and the full multimodal context while preserving its sign.

We summarize our contributions as follows.
\begin{itemize}
	\item We formulate MSA as a cooperative game. An exact Harsanyi decomposition of the learned value function separates unimodal effects from pairwise and tri-modal interactions.

	\item We propose HCG-MoE, an order-aware mixture of experts that estimates coalition values. Coalitions of the same order share a router and an expert bank.

	\item We introduce SDC to rescale each dividend in context while preserving its sign. Each calibrated term shows how much its coalition raises or lowers the final score.

\end{itemize}

\section{Related Work}

\subsection{Multimodal Sentiment Analysis}

Early MSA models combine modalities through multiplicative fusion \cite{zadeh2017tfn,liu2018lmf}, cross-modal attention \cite{tsai2019mult}, or language-guided adaptation \cite{rahman2020magbert}. Preserving unimodal cues during fusion is a complementary goal. MISA separates shared and modality-specific features \cite{hazarika2020misa}, Self-MM derives unimodal training targets \cite{yu2021selfmm}, and MMIM maximizes mutual information between the fused representation and its inputs \cite{han2021mmim}.

DIB and DashFusion use bottlenecks to select which cues pass through fusion \cite{huang2025dib,dashfusion2025}. Another concern is how to balance learning across modalities \cite{he2026ebmc}. KAN-MCP combines balanced learning with interpretable fusion through learned univariate functions \cite{luo2025kanmcp}.

A visual cue can reinforce the words in one utterance and contradict them in another. Mixtures of experts accommodate such variation through input-dependent routing \cite{jacobs1991moe,shazeer2017moe,fedus2022switch}. EMOE dynamically weights modality-specific experts for emotion recognition \cite{fang2025emoe}. I\textsuperscript{2}MoE specializes experts by interaction type and weights their outputs for each sample \cite{xin2025i2moe}. HCG-MoE groups experts by coalition order to estimate a sentiment value for each modality subset. These values let us compare what modalities predict jointly and separately.

\subsection{Game-Theoretic Interaction Modeling}

A modality's marginal contribution is the change in a coalition's value when that modality joins. Shapley values average these changes over all possible orders of arrival \cite{shapley1953value,lundberg2017shap}. MM-SHAP uses such attributions to measure modality use \cite{parcalabescu2023mmshap}, while sample-level modality valuation uses them to guide training \cite{wei2024modalityvaluation}.

A single attribution can obscure opposing effects. For example, the Shapley value for language can be small when the positive effect of the words offsets their share of a negative interaction with tone. InterSHAP separates unimodal contributions from cross-modal effects using the Shapley interaction index \cite{grabisch1999interaction,wenderoth2025intershap}. Shapley--Taylor assigns contributions to subsets up to a chosen order \cite{sundararajan2020shapleytaylor}.

Harsanyi dividends capture what each coalition adds beyond its sub-coalitions \cite{harsanyi1963bargaining,grabisch2016setfunctions}. Prior work uses these terms to analyze concepts learned by neural networks \cite{liu2023conceptdifficulty,zhou2024gameinteractions}. HarsanyiNet divides each encoded interaction equally among the participating features. Summing each feature's shares yields its exact Shapley value in one forward pass \cite{chen2023harsanyinet}. HCG-MoE retains each dividend as a separate term for calibration. In the example above, this lets the model adjust the negative interaction between words and tone separately from the positive effect of the words alone.

\subsection{Aggregation of Signed Evidence}

Adding all dividends to the baseline exactly recovers the full coalition's value. In this sum, every dividend has a unit coefficient. Yet the influence of an interaction on sentiment can depend on the other cues present. A smile, for example, may soften the contrast between words of praise and a flat tone.

The sign of each dividend indicates whether it raises or lowers the score relative to the baseline. A related distinction arises in decision theory when inputs lie on either side of a neutral reference. The Choquet integral models interactions among criteria through a capacity \cite{choquet1954capacity}. Bi-capacities extend this framework to bipolar scales, allowing positive and negative evaluations to influence the aggregate differently \cite{grabisch2007bicapacity1,grabisch2008bicapacity2}. Drawing on this distinction, SDC uses each dividend's sign and the full multimodal context to adjust its magnitude while preserving its direction.

\section{Method}

\subsection{Overview}

\begin{figure}[!htbp]
	\centering
	\includegraphics[width=\textwidth]{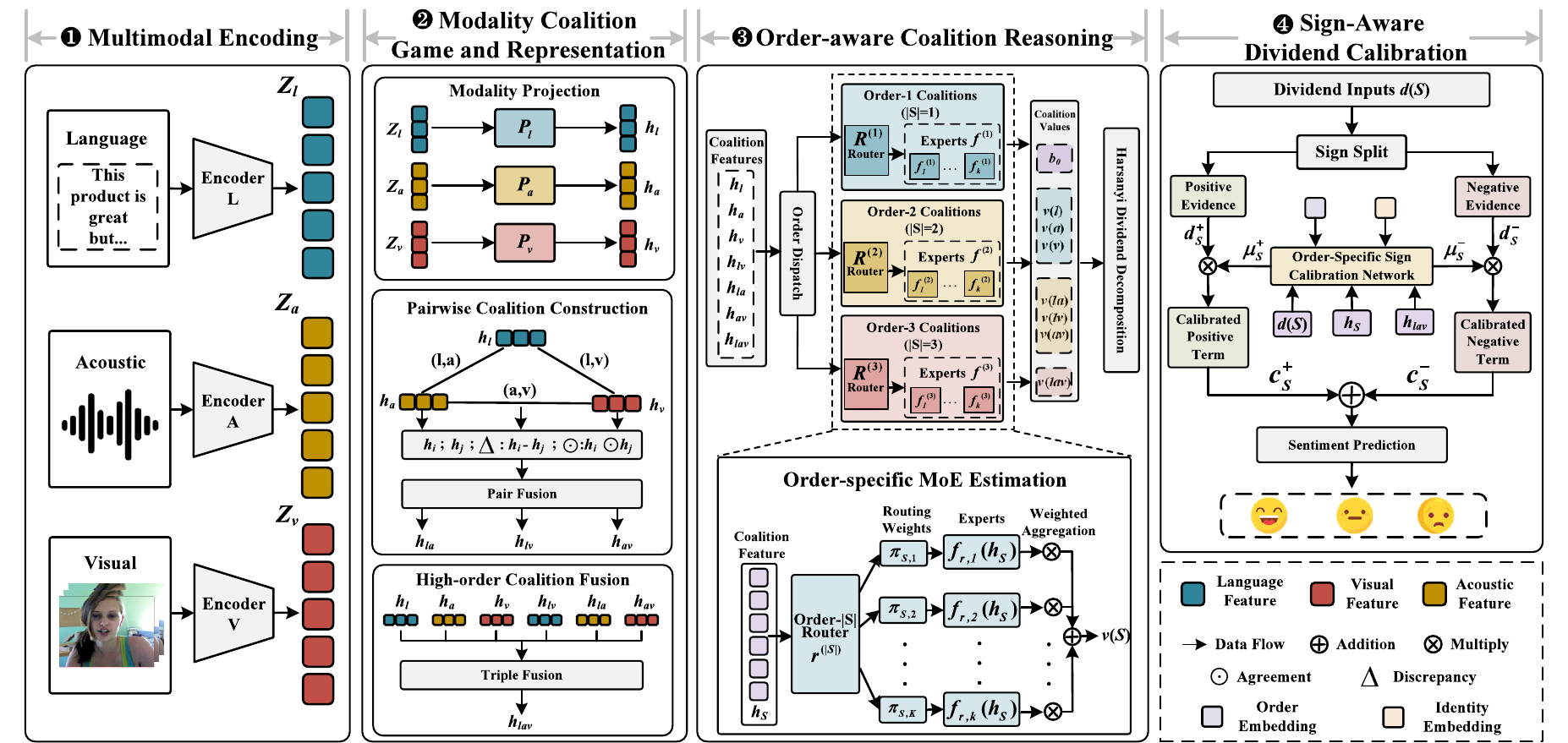}
	\caption{Overview of HCG-MoE. The model constructs interaction-aware coalition representations, estimates coalition values with order-aware experts, derives raw Harsanyi dividends through M\"obius inversion, and calibrates their magnitudes in context while preserving their signs.}
	\label{fig:hcg_moe_framework}
\end{figure}

Fig.~\ref{fig:hcg_moe_framework} summarizes the HCG-MoE pipeline. After encoding the language, acoustic, and visual inputs, the model constructs representations for all seven non-empty modality coalitions and estimates their values with order-aware expert banks. M\"obius inversion then derives the raw Harsanyi dividends. SDC rescales them using the multimodal context while preserving their signs.

\subsection{Modality Coalition Game and Representation}

We formulate MSA as a cooperative game over modality coalitions. Let \(\mathcal{M}=\{l,a,v\}\) be the modality set, where \(l\), \(a\), and \(v\) denote language, acoustic, and visual modalities, and let \(\mathbf{z}_l,\mathbf{z}_a,\mathbf{z}_v\in\mathbb{R}^{d_0}\) be the encoded modality features. For any subset \(S\subseteq\mathcal{M}\), the coalition value \(v(S)\) denotes the sentiment value inferred from the modalities in \(S\). The empty coalition value \(v(\varnothing)=b_0\) is a learnable global prior that is independent of sample-specific modality inputs. This game formulation provides the learned value function on which the subsequent Harsanyi decomposition is performed.

HCG-MoE constructs an interaction-aware coalition representation (ICR) for each non-empty coalition. It normalizes unimodal features, encodes pairwise differences and agreement, and combines both sets of features for the tri-modal coalition.
\begin{equation}
	\left\{
	\begin{aligned}
		\mathbf{h}_m & =\operatorname{LN}(\mathbf{z}_m) \in \mathbb{R}^{d_0}, \\
		\mathbf{h}_{ij}  & =g_{\mathrm{pair}}([\mathbf{h}_i;\mathbf{h}_j;\mathbf{h}_i-\mathbf{h}_j;\mathbf{h}_i\odot\mathbf{h}_j]) \in \mathbb{R}^{d_0}, \\
		\mathbf{h}_{lav} & =g_{\mathrm{tri}}([\mathbf{h}_l;\mathbf{h}_a;\mathbf{h}_v;\mathbf{h}_{la};\mathbf{h}_{lv};\mathbf{h}_{av}]) \in \mathbb{R}^{d_0}.
	\end{aligned}
	\right.
\end{equation}
Here, \(m\in\mathcal{M}\), \((i,j)\in\{(l,a),(l,v),(a,v)\}\), \([\,;\,]\) denotes concatenation, and \(\odot\) denotes element-wise multiplication for computing pairwise agreement cues \cite{tang2024transcp,zhu2022seqtr}. Thus, the seven coalition representations retain unimodal evidence, pairwise relations, and full tri-modal context in a common space.

\subsection{Order-Aware Coalition Value Estimation}

The coalition value estimator must account for the distinct input scopes associated with different coalition orders. First-order coalitions contain one modality, second-order coalitions contain a modality pair, and the third-order coalition contains the full multimodal context. Motivated by \cite{xin2025i2moe}, which uses interaction-specific experts to separate heterogeneous multimodal relations, HCG-MoE assigns a separate router and expert bank to each order rather than forcing these structurally different inputs to share one value-estimation rule.

For a coalition \(S\) of order \(r=|S|\), an order-specific router assigns weights to \(K_r\) scalar experts, whose outputs are combined into the coalition value:
\begin{equation}
	\begin{aligned}
		\pi_{S,k} & =\frac{\exp q_{r,k}(\mathbf{h}_S)}
		{\sum_{j=1}^{K_r}\exp q_{r,j}(\mathbf{h}_S)}, \\
		v(S) & =\sum_{k=1}^{K_r}\pi_{S,k}f_{r,k}(\mathbf{h}_S).
	\end{aligned}
\end{equation}
The router \(q_r\) and each scalar expert \(f_{r,k}\) are lightweight MLPs with nonlinear activations. All coalitions of the same order share one router and expert bank, whereas different orders use separate parameters; every expert in the selected bank is evaluated and combined. The experts are therefore not new game players but adaptive, order-conditioned estimators of the value function from which coalition residuals are derived.

We supervise unimodal and bimodal coalitions with the same target \(y\) and weight the mean loss at each order.
\begin{equation}
	\mathcal{L}_{\mathrm{coal}}
	=\sum_{r=1}^{2}\frac{\alpha_r}{|\mathcal{C}_r|}
	\sum_{S\in\mathcal{C}_r}\ell(v(S),y).
\end{equation}
Here, \(\mathcal{C}_r=\{S\subseteq\mathcal{M}:|S|=r\}\), and \(\ell\) denotes mean squared error (MSE). We set \(\alpha_1=0.5\) and \(\alpha_2=1\) for all datasets. This loss encourages each coalition value to predict sentiment directly without assuming that the label identifies ground-truth interactions.

Although the low-order estimators share the same sentiment target, each \(v(S)\) receives only the modalities contained in \(S\) and therefore learns a subset-conditioned estimate. The subsequent M\"obius transform defines each dividend relative to these estimators. We do not impose mutual-exclusivity or orthogonality across coalition values because different subsets may share sentiment information or provide opposing evidence. Consequently, the dividends are algebraically identifiable with respect to the learned subset-conditioned value function, but their magnitudes can reflect both multimodal structure and the estimation/supervision scheme; they are not presented as unique causal factors or ground-truth interactions.

\subsection{Harsanyi Dividend Decomposition}

The Harsanyi module converts the estimated coalition values into coalition-wise M\"obius residuals under the learned game. For any non-empty coalition \(S\), the raw Harsanyi dividend is defined by
\begin{equation}
	d(S)=\sum_{T\subseteq S}(-1)^{|S|-|T|}v(T).
\end{equation}
This formula subtracts the values assigned to sub-coalitions and leaves the M\"obius residual associated with coalition \(S\). Thus, within the learned game, a bimodal dividend is the residual beyond its two unimodal values, and the tri-modal dividend is the residual beyond all lower-order values.

For the three-modality game, this gives \(d_m=v_m-b_0\) for each unimodal coalition, \(d_{ij}=v_{ij}-v_i-v_j+b_0\) for each bimodal coalition, and \(d_{lav}=v_{lav}-v_{la}-v_{lv}-v_{av}+v_l+v_a+v_v-b_0\) for the tri-modal coalition. We refer to these as first-, second-, and third-order terms, respectively. This order-wise decomposition is a model-internal diagnostic of how the learned value function allocates residual evidence.

The relation to Shapley attribution clarifies why we keep dividends rather than immediately redistributing them. Specifically, the Shapley value of modality \(m\) is recovered as \(\phi_m=\sum_{S\subseteq\mathcal{M}:m\in S}d(S)/|S|\). This attribution is useful for asking how much one modality contributes on average, but it redistributes higher-order residuals into individual modality scores. HCG-MoE instead preserves the coalition-indexed terms as separate prediction and analysis units. The full-coalition value reconstructed from the dividends is
\begin{equation}
	\widehat{y}_{\mathrm{game}}=b_0+\sum_{\varnothing\neq S\subseteq\mathcal{M}}d(S).
\end{equation}
By M\"obius reconstruction, \(\widehat{y}_{\mathrm{game}}=v(\mathcal{M})\). Therefore, \(\mathcal{L}_{\mathrm{game}}=\ell(\widehat{y}_{\mathrm{game}},y)=\ell(v(\mathcal{M}),y)\) is an auxiliary full-coalition prediction loss. It keeps the full-modality value estimator predictive but does not independently constrain how that value is distributed among individual dividends.

\subsection{Sign-Aware Dividend Calibration}

SDC rescales each coalition's Harsanyi dividend \(d(S)\) while preserving its sign. The module predicts two positive scale factors for each coalition and applies the one corresponding to the sign of \(d(S)\). A zero dividend contributes zero.

For coalition \(S\), the calibration network takes \(\mathbf{q}_S=[\mathbf{h}_S;\mathbf{h}_{lav};d(S);\mathbf{e}_S;\mathbf{e}_{|S|}]\), where \(\mathbf{h}_S\) is the coalition representation, \(\mathbf{h}_{lav}\) is the full tri-modal context, and \(\mathbf{e}_S\) and \(\mathbf{e}_{|S|}\) are the learned coalition identity and order embeddings. The network \(G_{|S|}\) is shared across coalitions of the same order and predicts the two scale factors:
\begin{equation}
	\begin{aligned}
		\bigl[\mu_S^+,\mu_S^-\bigr]
		 & =\mathbf{1}+\delta\tanh\left(G_{|S|}(\mathbf{q}_S)\right).
	\end{aligned}
\end{equation}
We initialize the calibration network's output layer with zero weights and biases so that both scale factors start at one. This leaves each dividend unchanged, and the initial prediction equals the value of the full coalition. During training, SDC learns how much to amplify or attenuate each dividend based on the multimodal context. We use each dataset's validation set to choose a fixed limit \(\delta\in(0,1)\) on how far either scale factor can deviate from one.

To express both sign cases in one equation, let \(d_S^+=\operatorname{ReLU}(d(S))\) and \(d_S^-=\operatorname{ReLU}(-d(S))\) encode the two sign cases of the same dividend. Both are nonnegative, and at most one is nonzero. SDC computes the calibrated contribution \(c(S)\) and adds the contributions from all non-empty coalitions to the learned baseline \(b_0\):
\begin{equation}
	c(S)=\mu_S^+d_S^+-\mu_S^-d_S^-,
	\qquad
	\widehat{y}=b_0+
	\sum_{\varnothing\neq S\subseteq\mathcal{M}}c(S).
\end{equation}
The positive factors preserve the sign of each dividend and bound its change in magnitude by \(\delta |d(S)|\). The raw dividends \(d(S)\) decompose the learned value function \(v\), and the calibrated contributions \(c(S)\) determine the final score.

\subsection{Training Objective}

We combine the calibrated prediction loss with auxiliary supervision for the full coalition and low-order coalitions.
\begin{equation}
	\mathcal{L}
	=\ell(\widehat{y},y)
	+\lambda_{\mathrm{game}}\mathcal{L}_{\mathrm{game}}
	+\lambda_{\mathrm{coal}}\mathcal{L}_{\mathrm{coal}}.
\end{equation}
\section{Experiments}

\subsection{Experimental Setup}

We use unaligned CMU-MOSI, CMU-MOSEI, and CH-SIMS inputs \cite{zadeh2016mosi,zadeh2018mosei,yu2020chsims,mao-etal-2022-sena} with BERT, librosa, and OpenFace for language, acoustic, and visual features, respectively \cite{devlin2019bert,mcfee2015librosa,baltrusaitis2018openface}. We report MAE, Pearson correlation (Corr), Acc-2, Acc-5, and F1 on all datasets, plus Acc-7 on MOSI and MOSEI and Acc-3 on CH-SIMS. For MOSI and MOSEI, Acc-2 and F1 use Has0/Non0 where available. Has0 groups zero scores with positive scores. Non0 excludes examples with zero labels and counts scores above zero as positive. Dashes mark unavailable comparisons. We train on an NVIDIA RTX 3090 with AdamW for up to 100 epochs (batch size 64, weight decay \(1\times10^{-4}\)). Learning rates are \(2\times10^{-5}\) for BERT and \(1\times10^{-4}\) otherwise. We use a hidden size of 128 and dropout of 0.3. We fine-tune BERT-base-uncased for CMU-MOSI and CMU-MOSEI and BERT-base-Chinese for CH-SIMS.

\begin{table}[!htbp]\centering\footnotesize\setlength{\tabcolsep}{0pt}\renewcommand{\arraystretch}{1.1}
\begin{tabular}{@{}L{0.12\textwidth}
		C{0.06\textwidth}C{0.06\textwidth}C{0.098\textwidth}C{0.062\textwidth}C{0.062\textwidth}C{0.098\textwidth}
		C{0.06\textwidth}C{0.06\textwidth}C{0.098\textwidth}C{0.062\textwidth}C{0.062\textwidth}C{0.098\textwidth}@{}}
		\toprule
		\multirow{2}{*}{\textbf{Method}}
		 & \multicolumn{6}{c}{\textbf{CMU-MOSI}}
		 & \multicolumn{6}{c}{\textbf{CMU-MOSEI}} \\
		\cmidrule(lr){2-7}\cmidrule(lr){8-13}
		 & \textbf{MAE}$\downarrow$ & \textbf{Corr}$\uparrow$ & \textbf{Acc-2}$\uparrow$ & \textbf{Acc-5}$\uparrow$ & \textbf{Acc-7}$\uparrow$ & \textbf{F1}$\uparrow$
		 & \textbf{MAE}$\downarrow$ & \textbf{Corr}$\uparrow$ & \textbf{Acc-2}$\uparrow$ & \textbf{Acc-5}$\uparrow$ & \textbf{Acc-7}$\uparrow$ & \textbf{F1}$\uparrow$ \\
		\midrule
		TFN$^{*}$ & 0.947 & 0.673 & \twoval{77.99}{79.08} & - & 34.46 & \twoval{77.95}{79.11} & 0.572 & 0.714 & \twoval{78.50}{81.89} & - & 51.60 & \twoval{78.96}{81.74} \\
		LMF$^{*}$ & 0.950 & 0.651 & \twoval{77.90}{79.18} & - & 33.82 & \twoval{77.80}{79.15} & 0.575 & 0.716 & \twoval{80.54}{83.48} & - & 51.59 & \twoval{80.94}{83.36} \\
		MulT$^{*}$ & 0.880 & 0.702 & \twoval{79.71}{80.98} & 42.68 & 36.91 & \twoval{79.63}{80.95} & 0.559 & 0.733 & \twoval{81.15}{84.63} & 54.18 & 52.84 & \twoval{81.56}{84.52} \\
		MISA$^{*}$ & 0.777 & 0.778 & \twoval{81.84}{83.54} & 47.08 & 41.37 & \twoval{81.82}{83.58} & 0.557 & 0.751 & \twoval{80.67}{84.67} & 53.63 & 52.05 & \twoval{81.12}{84.66} \\
		Self-MM$^{\dagger}$ & 0.708 & 0.796 & \twoval{83.44}{85.46} & 53.47 & 46.67 & \twoval{83.36}{85.43} & 0.535 & 0.761 & \twoval{82.09}{84.76} & 53.54 & 53.65 & \twoval{82.43}{84.67} \\
		ALMT$^{\dagger}$ & 0.738 & 0.776 & \twoval{83.24}{85.37} & 50.29 & 44.75 & \twoval{83.41}{85.46} & 0.534 & 0.771 & \twoval{82.34}{85.94} & 55.05 & 53.32 & \twoval{81.85}{85.93} \\
		EUAR & 0.711 & 0.789 & \twoval{83.24}{84.58} & - & 48.18 & \twoval{\textbf{84.22}}{84.58} & 0.596 & 0.785 & \twoval{82.20}{85.64} & - & 51.07 & \twoval{82.02}{85.46} \\
		DIB & 0.715 & 0.800 & -/85.60 & - & 47.40 & -/85.60 & 0.588 & \textbf{0.790} & \twoval{-}{86.00} & - & 53.50 & \twoval{-}{86.00} \\
		DashFusion & 0.709 & 0.796 & \twoval{\textbf{84.26}}{85.82} & - & 45.63 & \twoval{84.17}{85.78} & 0.524 & 0.784 & \twoval{82.27}{86.30} & - & 53.12 & \twoval{82.70}{86.24} \\
		DLF & 0.731 & 0.781 & \twoval{-}{85.06} & 52.33 & 47.08 & \twoval{-}{85.04} & 0.536 & 0.764 & \twoval{-}{85.42} & 55.70 & 53.90 & \twoval{-}{85.27} \\
		SMCIR & 0.696 & 0.804 & \twoval{83.15}{84.82} & - & - & \twoval{83.12}{84.80} & 0.523 & 0.777 & \twoval{83.34}{86.35} & - & - & \twoval{83.76}{86.35} \\
		FUSE-Net & 0.688 & 0.798 & \twoval{83.53}{85.83} & - & 49.27 & \twoval{83.75}{\textbf{85.96}} & 0.527 & 0.772 & \twoval{\textbf{84.52}}{85.88} & - & 54.32 & \twoval{\textbf{84.50}}{86.14} \\
		\midrule
		\rowcolor{oursrow}
		\textbf{HCG-MoE} & \textbf{0.687} & \textbf{0.805} & \twoval{83.67}{\textbf{86.08}} & \textbf{56.85} & \textbf{49.91} & \twoval{83.49}{85.81} & \textbf{0.520} & 0.776 & \twoval{83.95}{\textbf{86.42}} & \textbf{55.91} & \textbf{54.54} & \twoval{84.04}{\textbf{86.50}} \\
		\bottomrule
	\end{tabular}
	\caption{Comparison on CMU-MOSI and CMU-MOSEI datasets. Best results among the listed methods are in bold. $^{*}$ indicates results obtained from \cite{mao-etal-2022-sena}. $^{\dagger}$ indicates results reproduced under the same settings. All other baseline entries follow the original papers.}
	\label{tab:main_results}
\end{table}

\subsection{Baselines}
Established baselines include TFN and LMF for tensor fusion \cite{zadeh2017tfn,liu2018lmf}, MulT for cross-modal attention \cite{tsai2019mult}, and MISA and Self-MM for modality representation learning \cite{hazarika2020misa,yu2021selfmm}. Recent baselines place more emphasis on selecting cues during fusion, as in ALMT, EUAR, DIB, DLF, and DashFusion \cite{zhang2023learning,gao2024enhanced,huang2025dib,wang2025dlf,dashfusion2025}, or on refining modality representations, as in DEVA, SMCIR, and FUSE-Net \cite{wu2025enriching,chen2026sample,yang2026factorize}.

\subsection{Overall Performance}

\begin{wraptable}{r}{0.54\linewidth}\centering\scriptsize\setlength{\tabcolsep}{0pt}\renewcommand{\arraystretch}{1.12}
\vspace{-13.5pt}
\begin{tabular}{@{}L{0.212\linewidth}C{0.133\linewidth}C{0.127\linewidth}C{0.140\linewidth}C{0.140\linewidth}C{0.140\linewidth}C{0.108\linewidth}@{}}
		\toprule
		\textbf{Method} & \textbf{MAE}$\downarrow$ & \textbf{Corr}$\uparrow$ & \textbf{Acc-2}$\uparrow$ & \textbf{Acc-3}$\uparrow$ & \textbf{Acc-5}$\uparrow$ & \textbf{F1}$\uparrow$ \\
		\midrule
		TFN$^{*}$ & 0.432 & 0.591 & 78.38 & 65.12 & 39.30 & 78.62 \\
		LMF$^{*}$ & 0.441 & 0.575 & 77.77 & 64.68 & 40.53 & 77.88 \\
		MulT$^{*}$ & 0.453 & 0.564 & 78.56 & 64.77 & 37.94 & 79.66 \\
		MISA$^{*}$ & 0.447 & 0.563 & 76.54 & - & - & 76.59 \\
		Self-MM$^{\dagger}$ & 0.428 & 0.590 & 77.64 & 64.68 & 41.76 & 77.85 \\
		ALMT$^{\dagger}$ & 0.450 & 0.535 & 78.59 & 64.98 & 40.70 & 78.94 \\
		DashFusion & 0.416 & 0.601 & 79.21 & 66.82 & 44.24 & 79.39 \\
		DEVA & 0.424 & 0.583 & 79.64 & 65.42 & 43.07 & 80.32 \\
		\rowcolor{oursrow}
		\textbf{HCG-MoE} & \textbf{0.406} & \textbf{0.614} & \textbf{80.67} & \textbf{68.05} & \textbf{45.15} & \textbf{80.78} \\
		\bottomrule
	\end{tabular}
	\caption{Comparison on the CH-SIMS dataset. Best results among the listed methods are in bold. $^{*}$ indicates results obtained from  \cite{mao-etal-2022-sena}; $^{\dagger}$ indicates results reproduced under the same settings. All other baseline results are reported in the original papers.}
	\label{tab:sims_results}
\end{wraptable}

On CMU-MOSI and CMU-MOSEI, HCG-MoE has the highest reported Acc-5 and Acc-7 and the lowest MAE among the methods in Tab.~\ref{tab:main_results}. It also has the highest Corr on CMU-MOSI. The binary classification results depend on how neutral labels are treated. Under Non0, HCG-MoE leads in Acc-2 on both datasets but ranks first in F1 only on CMU-MOSEI. Under Has0, other methods achieve higher Acc-2 and F1 on both datasets.

On the Chinese-language CH-SIMS benchmark, HCG-MoE ranks first on all six reported metrics, including Acc-2 and F1 (Tab.~\ref{tab:sims_results}). Its higher Acc-3 and Acc-5 scores extend the trend in fine-grained classification to a different language and sentiment scale.

\subsection{Ablation Study}

\begin{wraptable}{r}{0.56\linewidth}\centering\scriptsize\setlength{\tabcolsep}{0pt}\renewcommand{\arraystretch}{1.12}
\vspace{-13.5pt}
\begin{tabular}{@{}L{0.212\linewidth}C{0.101\linewidth}C{0.101\linewidth}C{0.193\linewidth}C{0.104\linewidth}C{0.104\linewidth}C{0.185\linewidth}@{}}
		\toprule
		\textbf{Variant} & \textbf{MAE} & \textbf{Corr}  & \textbf{Acc-2} & \textbf{Acc-5} & \textbf{Acc-7} & \textbf{F1} \\
		\midrule
		\rowcolor{oursrow}
		\textbf{HCG-MoE} & \textbf{0.687} & \textbf{0.805} & \textbf{83.67}/\textbf{86.08} & \textbf{56.85} & \textbf{49.91} & \textbf{83.49}/\textbf{85.81} \\
		\midrule
		\multicolumn{7}{@{}c}{\emph{\textbf{Interaction-Aware Coalition Representation (ICR)}}} \\
		w/o ICR & 0.698 & 0.795 & 81.92/83.84 & 54.96 & 48.59 & 81.81/83.79 \\
		MeanPair & 0.699 & 0.796 & 82.46/84.25 & 55.49 & 48.93 & 82.38/84.23 \\
		\midrule
		\multicolumn{7}{@{}c}{\emph{\textbf{Order-Aware Coalition Value Estimation}}} \\
		Shared-MoE & 0.695 & 0.801 & 82.80/84.81 & 54.66 & 48.35 & 82.67/84.75 \\
		Shared-Reg & 0.696 & 0.800 & 82.46/84.10 & 55.68 & 48.79 & 82.35/84.04 \\
		\midrule
		\multicolumn{7}{@{}c}{\emph{\textbf{Sign-Aware Dividend Calibration (SDC)}}} \\
		Sum & 0.700 & 0.796 & 82.70/84.71 & 55.88 & 48.73 & 82.55/84.63 \\
		MLP & 0.704 & 0.796 & 82.51/84.30 & 54.08 & 48.40 & 82.43/84.28 \\
		\midrule
		\multicolumn{7}{@{}c}{\emph{\textbf{Training Objective}}} \\
		w/o \(\mathcal{L}_{\mathrm{game}}\) & 0.697 & 0.800 & 82.80/84.76 & 54.37 & 47.81 & 82.69/84.71 \\
		w/o \(\mathcal{L}_{\mathrm{coal}}\) & 0.696 & 0.799 & 82.55/84.15 & 54.71 & 48.10 & 82.49/84.14 \\
		w/o \(\mathcal{L}_{\mathrm{aux}}\) & 0.697 & 0.795 & 83.09/85.01 & 55.44 & 48.84 & 82.96/84.95 \\
		\bottomrule
	\end{tabular}
	\caption{Ablation study on CMU-MOSI. Lower MAE is better.}
	\label{tab:ablation}
\end{wraptable}

Tab.~\ref{tab:ablation} examines four design choices. For coalition representation, w/o~ICR removes the difference and product cues from each pair, retaining only the two concatenated unimodal features and excluding pairwise representations from the tri-modal input. MeanPair instead uses the mean of its two modalities as each pair input.

For value estimation, Shared-MoE applies one MoE bank to all seven coalitions, while Shared-Reg uses a single shared regressor and removes expert routing.

For calibration, Sum reconstructs the prediction by directly summing the raw dividends with unit coefficients, whereas MLP feeds all coalition representations and dividends to an unconstrained predictor.

Finally, w/o~\(\mathcal{L}_{\mathrm{game}}\) removes full-coalition supervision, w/o~\(\mathcal{L}_{\mathrm{coal}}\) removes low-order supervision, and w/o~\(\mathcal{L}_{\mathrm{aux}}\) removes both.

Both representation variants degrade every metric family, showing that the learned interaction cues cannot be replaced by simple concatenation or averaging. Shared-MoE and Shared-Reg both increase MAE and reduce Corr relative to HCG-MoE, indicating that one estimator shared across coalition orders is less effective than order-aware estimation under this setting. Sum weakens regression and binary prediction, while MLP gives the largest MAE and the lowest Acc-5 among the calibration variants; thus, the gain is not explained by aggregation flexibility alone. Removing \(\mathcal{L}_{\mathrm{game}}\), \(\mathcal{L}_{\mathrm{coal}}\), or both increases MAE and reduces Corr. These results support supervising both the full coalition and its subsets.

\begin{figure}[!htbp]
\begin{minipage}[t]{0.5\linewidth}\vspace{0pt}\centering
\includegraphics[width=\linewidth]{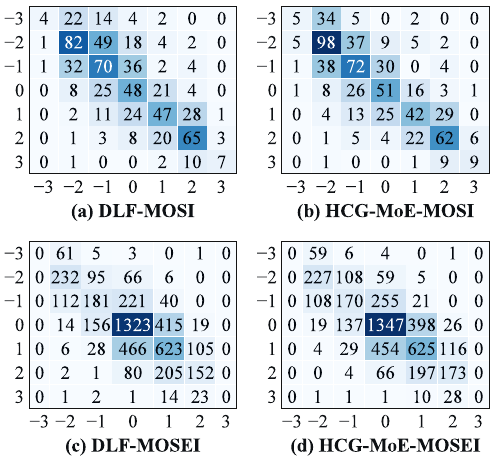}
	\caption{Raw seven-class confusion counts of DLF and HCG-MoE on CMU-MOSI and CMU-MOSEI. Panels in each row share the same color scale.}
	\label{fig:fine_grained_confusion}
\end{minipage}\hfill
\begin{minipage}[t]{0.475\linewidth}\vspace{0pt}\centering
\includegraphics[width=\linewidth]{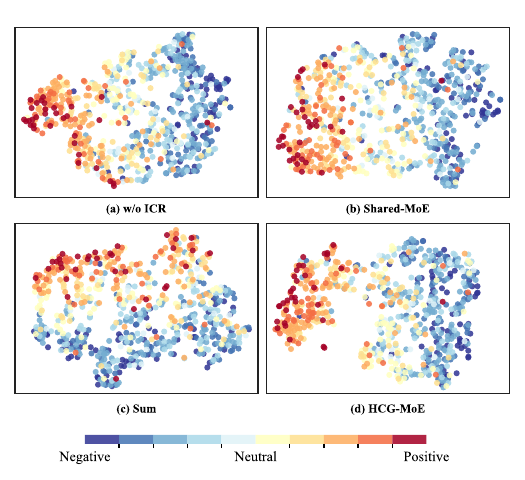}
	\caption{t-SNE visualization of CMU-MOSI decision features. Colors encode ground-truth sentiment; panels compare w/o~ICR, Shared-MoE, Sum, and HCG-MoE.}
	\label{fig:feature_tsne}
\end{minipage}
\end{figure}

\subsection{Fine-Grained Comparison}

In Fig.~\ref{fig:fine_grained_confusion}, HCG-MoE correctly classifies 339 CMU-MOSI samples compared with 323 for DLF. The largest gain is at \(-2\), where HCG-MoE makes 98 correct predictions versus 82 for DLF and misclassifies fewer samples as \(-1\) (37 versus 49). On CMU-MOSEI, the selected HCG-MoE checkpoint yields 2,542 correct predictions versus 2,511 for DLF. It correctly identifies 24 more neutral and 21 more moderately positive samples but also labels more mildly negative samples as neutral (255 versus 221). Neither model predicts either extreme class on CMU-MOSEI.

\subsection{Order-Wise Contribution Analysis}

\begin{wraptable}{r}{0.48\linewidth}\centering\scriptsize\setlength{\tabcolsep}{1pt}\renewcommand{\arraystretch}{1.12}
\vspace{-13.5pt}
\begin{tabular*}{\linewidth}{@{\extracolsep{\fill}}lccc@{}}
		\toprule
		\textbf{Dataset}
		 & \textbf{1st-order}
		 & \textbf{2nd-order}
		 & \textbf{3rd-order} \\
		\midrule

		CMU-MOSI
		 & $56.2{\pm}1.4$
		 & $23.5{\pm}0.8$
		 & $20.3{\pm}1.4$ \\

		CMU-MOSEI
		 & $46.3{\pm}0.2$
		 & $27.3{\pm}0.2$
		 & $26.4{\pm}0.1$ \\

		CH-SIMS
		 & $55.8{\pm}6.2$
		 & $22.6{\pm}3.5$
		 & $21.6{\pm}3.1$ \\

		\bottomrule
	\end{tabular*}
	\caption{
		Order-wise shares (\%) of absolute calibrated contribution magnitudes.
		Values are reported as mean $\pm$ standard deviation.
	}
	\label{tab:order_share}
\end{wraptable}

Tab.~\ref{tab:order_share} reports HCG-MoE's order-balanced magnitude profile: for each sample, we average \(\lvert c(S)\rvert\) within each order and normalize the three order means to sum to one. Within this profile, first-order terms remain largest on CMU-MOSI and CH-SIMS, but higher-order terms still account for 43.8\% and 44.2\%; on CMU-MOSEI, their 53.7\% combined share exceeds the 46.3\% first-order share. Across runs, HCG-MoE's order shares vary least on CMU-MOSEI and most on CH-SIMS. These absolute-value shares describe contribution magnitude; the signed terms determine support or opposition.

\subsection{Feature Visualization}

Fig.~\ref{fig:feature_tsne} shows \mbox{t-SNE} projections of the CMU-MOSI decision features. These features include raw Harsanyi dividends and calibrated coalition contributions. In the w/o~ICR and Shared-MoE variants, local neighborhoods contain a wider mix of sentiment labels, especially around neutral and weakly polarized samples. Direct summation preserves some sentiment ordering but produces less coherent separation between positive and negative regions. In contrast, the full HCG-MoE forms a clearer polarity-aware geometry, with neutral samples lying between more polarized groups. This qualitative pattern complements the component comparisons in Tab.~\ref{tab:ablation}.

\begin{figure}[!htbp]
\begin{minipage}[t]{0.57\linewidth}\vspace{0pt}\centering
\includegraphics[width=\linewidth]{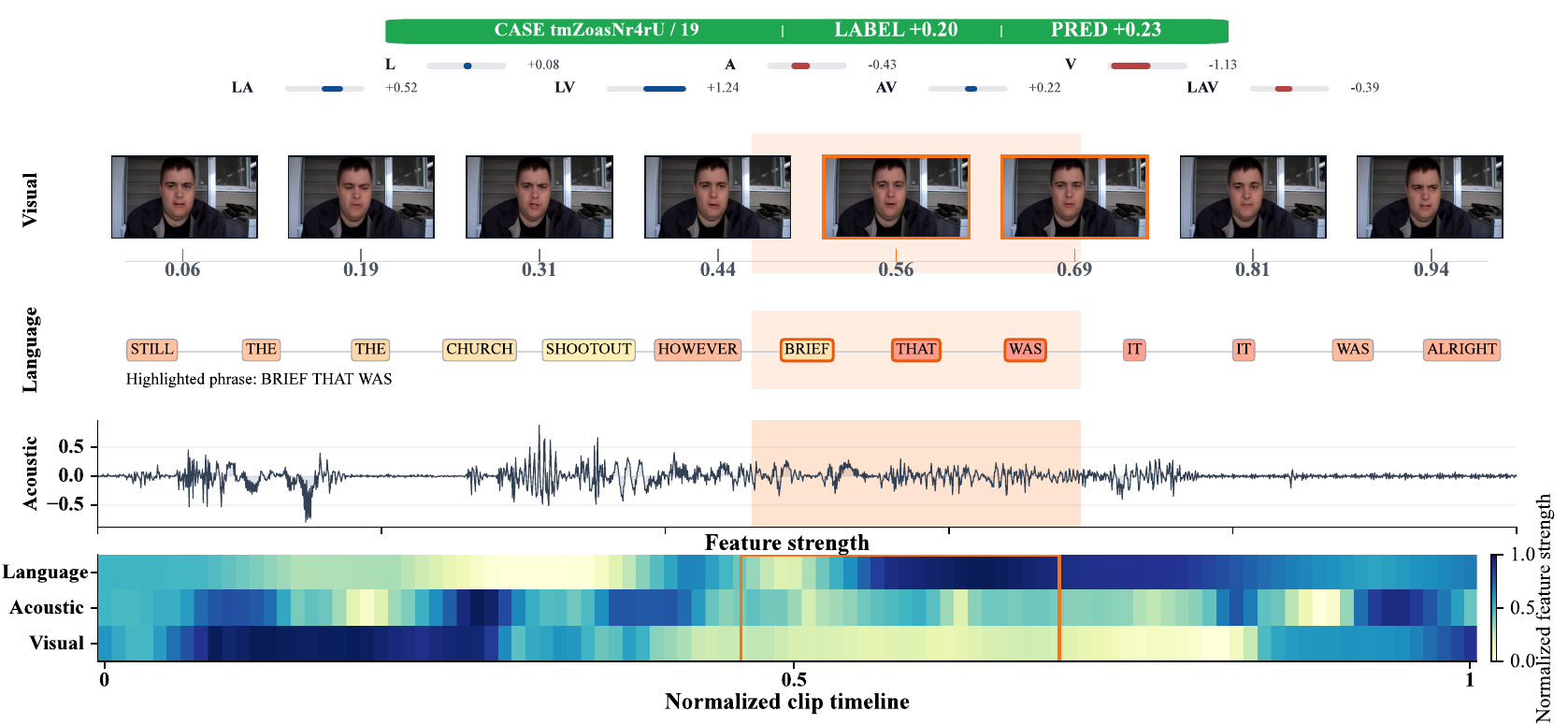}
	\caption{Qualitative analysis of a CMU-MOSI sample. The highlighted interval aligns the visual frames, words, and acoustic waveform with the normalized feature strengths; the top bars report raw Harsanyi dividends.}
	\label{fig:case_study}
\end{minipage}\hfill
\begin{minipage}[t]{0.405\linewidth}\vspace{0pt}\centering
\includegraphics[width=\linewidth]{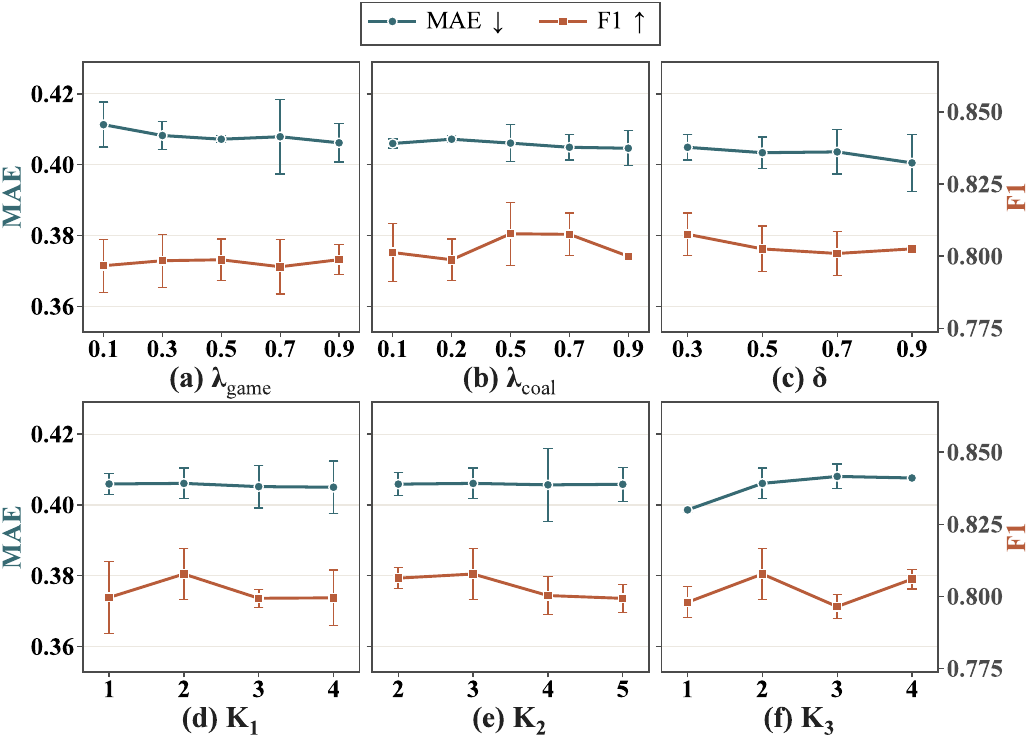}
	\caption{Parameter sensitivity on CH-SIMS. The top row varies the loss and calibration settings, and the bottom row varies expert counts. Curves report MAE and F1.}
	\label{fig:sims_parameter_sensitivity}
\end{minipage}
\end{figure}

\subsection{Parameter Sensitivity}

Fig.~\ref{fig:sims_parameter_sensitivity} examines six settings on CH-SIMS using both MAE and F1. The loss-weight and calibration sweeps remain relatively stable, with overlapping error bars across most neighboring values, indicating limited sensitivity within the tested ranges rather than a sharp optimum. The \(K_1\) and \(K_2\) sweeps show similarly small MAE changes. The clearest metric trade-off appears for \(K_3\): one expert gives the lowest MAE, whereas two experts yield the highest F1. Overall, performance remains stable around compact configurations, and increasing the number of experts provides no consistent benefit.

\subsection{Qualitative Case Study}

Fig.~\ref{fig:case_study} presents a mildly positive utterance centered on the highlighted phrase ``BRIEF THAT WAS.'' Within this interval, the normalized language feature strength rises, while the acoustic and visual features show smaller changes. In the raw Harsanyi decomposition, the visual singleton contributes negative evidence, and the language--visual coalition has the largest positive dividend ($+1.24$). The opposing signs show that the visual cue contributes differently on its own and in combination with language. After calibration, HCG-MoE predicts $+0.23$, close to the annotated score of $+0.20$.

\section{Conclusions}

HCG-MoE uses order-aware experts to learn a coalition game for multimodal sentiment analysis. The Harsanyi decomposition separates unimodal evidence from pairwise and tri-modal interactions. By keeping these contributions distinct throughout calibration and prediction, HCG-MoE reveals how different sources of evidence reinforce or offset one another in shaping the final sentiment score.

Across benchmarks, HCG-MoE shows more consistent gains in predicting sentiment intensity than in classifying polarity. Future work could estimate coalition values for individual phrases to identify when tone and facial expressions reinforce or temper the sentiment conveyed by words.

\section*{Acknowledgments}
\begin{samepage}

	This work was supported by the City-University Cooperation Funding Project (YZ2025208) and the Postgraduate Research \& Practice Innovation Program of Jiangsu Province (26CXJH6810 and 26CXJH6814).\par
\end{samepage}

\clearpage
\renewcommand{\bibfont}{\fontsize{8}{9.7}\selectfont}
\setlength{\bibsep}{0.5pt}
\interlinepenalty=10000
\bibliographystyle{unsrtnat-no-in}
\bibliography{aaai2027}
\appendix
\renewcommand{\theHsection}{app.\Alph{section}}
\renewcommand{\theHsubsection}{\theHsection.\arabic{subsection}}
\interlinepenalty=0
\setlength{\intextsep}{7pt}
\setlength{\abovecaptionskip}{4pt}
\setcounter{table}{0}
\setcounter{figure}{0}
\renewcommand{\thetable}{A\arabic{table}}
\renewcommand{\thefigure}{A\arabic{figure}}
\renewcommand{\theHtable}{app.\arabic{table}}
\renewcommand{\theHfigure}{app.\arabic{figure}}
\section{Reproducibility Details}
\begingroup\small
\subsection{Datasets and Preprocessing}
CMU-MOSI \cite{zadeh2016mosi} and CMU-MOSEI \cite{zadeh2018mosei} cover English opinion videos on a common scale of \([-3,3]\). The latter expands coverage from 89 to 1,000 speakers. CH-SIMS \cite{yu2020chsims} tests whether the same model works for Mandarin clips on a narrower scale of \([-1,1]\). We use its multimodal target for all coalitions.

We use unaligned inputs \cite{mao-etal-2022-sena} with features from BERT, OpenFace, and librosa \cite{devlin2019bert,baltrusaitis2018openface,mcfee2015librosa}. In Tab.~\ref{tab:dataset_config}, \(L_{\max}\) denotes the language sequence limit. Feature dimensions follow language, visual, and acoustic order.

\begin{table}[H]
\centering\small
\setlength{\tabcolsep}{2pt}
\renewcommand{\arraystretch}{1.06}
\begin{tabular*}{\linewidth}{@{\extracolsep{\fill}}lccc@{}}
\toprule
\textbf{Property} & \textbf{CMU-MOSI} & \textbf{CMU-MOSEI} & \textbf{CH-SIMS} \\
\midrule
		Language & English & English & Chinese \\
		Number of samples & 2,199 & 22,856 & 2,281 \\
		Train / validation / test & 1,284 / 229 / 686 & 16,326 / 1,871 / 4,659 & 1,368 / 456 / 457 \\
		Language encoder & BERT-base-uncased & BERT-base-uncased & BERT-base-Chinese \\
		\(L_{\max}\) & 50 & 50 & 39 \\
		\(d_l/d_v/d_a\) & 768 / 20 / 5 & 768 / 35 / 74 & 768 / 709 / 33 \\
		\(\lambda_{\mathrm{game}}\) & 0.3 & 0.5 & 0.5 \\
		\(\lambda_{\mathrm{coal}}\) & 0.2 & 0.6 & 0.5 \\
		SDC range \(\delta\) & 0.3 & 0.3 & 0.3 \\
		\(K_1/K_2/K_3\) & 2 / 3 / 2 & 2 / 3 / 2 & 2 / 3 / 2 \\
		\midrule
		\(\lambda_{\mathrm{game}}\) grid & \(\{0.0,0.1,0.3,0.5\}\) & \(\{0.1,0.3,0.5,0.7,0.9\}\) & \(\{0.1,0.3,0.5,0.7,0.9\}\) \\
		\(\lambda_{\mathrm{coal}}\) grid & \(\{0.0,0.1,0.2,0.3,0.4\}\) & \(\{0.2,0.4,0.6,0.8\}\) & \(\{0.1,0.2,0.5,0.7,0.9\}\) \\
		\(\delta\) grid & \(\{0.1,0.3,0.5\}\) & \(\{0.3,0.5,0.7,0.9\}\) & \(\{0.3,0.5,0.7,0.9\}\) \\
		\(K_1/K_2/K_3\) grids & \(1{:}4/2{:}5/1{:}4\) & \(1{:}4/2{:}5/1{:}4\) & \(1{:}4/2{:}5/1{:}4\) \\
		\bottomrule
	\end{tabular*}
\caption{Dataset statistics and hyperparameters. The interval \(a{:}b\) includes every integer from \(a\) through \(b\).}
\label{tab:dataset_config}
\end{table}

\subsection{Optimization and Hyperparameters}
We train for up to 100 epochs with AdamW (batch size 64, weight decay \(10^{-4}\)). The learning rate is \(2\times10^{-5}\) for BERT and \(10^{-4}\) elsewhere. We use a hidden size of 128, dropout of 0.3, MSE loss, and \((\alpha_1,\alpha_2)=(0.5,1)\). We vary one hyperparameter at a time using seeds 1111, 1112, and 1113 (Appendix~\ref{app:sensitivity}).

\subsection{Evaluation Metrics}
We measure absolute error with MAE and linear agreement with Pearson correlation. F1 is weighted by class frequency. For CMU-MOSI and CMU-MOSEI, we clip predictions and labels to \([-2,2]\) for Acc-5 and \([-3,3]\) for Acc-7 before rounding to the nearest integer. Has0 groups zero with positive scores. Non0 excludes zero labels and counts strictly positive predictions as positive.

For CH-SIMS, we clip scores to \([-1,1]\). The cut points are \(0\) for Acc-2, \(\{-0.1,0.1\}\) for Acc-3, and \(\{-0.7,-0.1,0.1,0.7\}\) for Acc-5. A score on a cut point belongs to the lower interval.

\endgroup
\clearpage
\section{Optimization and Decomposition Order}
Algorithm~\ref{alg:hcg_moe_training} computes raw dividends in increasing order of coalition size. The recursion subtracts the dividends of all strict subsets, including the empty coalition. Only raw dividends enter this recursion. The calibrated terms enter the final prediction.

\begin{algorithm}[H]
	\caption{Joint optimization and dividend construction in HCG-MoE.}
	\label{alg:hcg_moe_training}
	\small
	\begin{algorithmic}[1]
		\Require Mini-batch \(\mathcal{B}=\{(\mathbf{x}_l,\mathbf{x}_a,\mathbf{x}_v,y)\}\), modality set \(\mathcal{M}=\{l,a,v\}\), parameters \(\Theta\)
		\Ensure Updated model parameters \(\Theta\)
		\State Encode and pool each modality to obtain \(\mathbf{z}_l,\mathbf{z}_a,\mathbf{z}_v\)
		\State Construct \(\mathbf{h}_S\) for every \(S\in 2^{\mathcal{M}}\setminus\{\varnothing\}\)
		\State Set \(v(\varnothing)\gets b_0\)
		\ForAll{\(S\in 2^{\mathcal{M}}\setminus\{\varnothing\}\)}
		\State \(r\gets |S|\), \(\boldsymbol{\pi}_S\gets\operatorname{softmax}(q_r(\mathbf{h}_S))\)
		\State \(v(S)\gets\sum_{k=1}^{K_r}\pi_{S,k}f_{r,k}(\mathbf{h}_S)\)
		\EndFor
		\State Set \(d(\varnothing)\gets b_0\)
		\ForAll{non-empty coalitions \(S\), in increasing order of \(|S|\)}
		\State \(d(S)\gets v(S)-\sum_{T\subsetneq S}d(T)\)
		\State \(d_S^+\gets\operatorname{ReLU}(d(S))\), \(d_S^-\gets\operatorname{ReLU}(-d(S))\)
		\State \([\mu_S^+,\mu_S^-]\gets\mathbf{1}+\delta\tanh G_{|S|}([\mathbf{h}_S;\mathbf{h}_{lav};d(S);\mathbf{e}_S;\mathbf{e}_{|S|}])\)
		\EndFor
		\State \(\widehat y_{\mathrm{game}}\gets b_0+\sum_{S\neq\varnothing}d(S)\)
		\State \(\widehat y\gets b_0+\sum_{S\neq\varnothing}(\mu_S^+d_S^+-\mu_S^-d_S^-)\)
		\State \(\mathcal{L}_{\mathrm{uni}}\gets\frac{1}{3}\sum_{m\in\mathcal{M}}\ell(v(\{m\}),y)\)
		\State \(\mathcal{L}_{\mathrm{pair}}\gets\frac{1}{3}\sum_{S:\,|S|=2}\ell(v(S),y)\)
		\State \(\mathcal{L}_{\mathrm{coal}}\gets\alpha_1\mathcal{L}_{\mathrm{uni}}+\alpha_2\mathcal{L}_{\mathrm{pair}}\)
		\State \(\mathcal{L}\gets\ell(\widehat y,y)+\lambda_{\mathrm{game}}\ell(\widehat y_{\mathrm{game}},y)+\lambda_{\mathrm{coal}}\mathcal{L}_{\mathrm{coal}}\)
		\State Update \(\Theta\) with AdamW using \(\nabla_{\Theta}\mathcal{L}\)
	\end{algorithmic}
\end{algorithm}

\subsection{Sign Preservation and Bounded Deviation of SDC}
\textbf{Proposition.} For \(0<\delta<1\), calibration preserves the sign of each nonzero dividend. For every non-empty coalition \(S\), the change in its contribution and the change in the full prediction satisfy
\[
 |c(S)-d(S)|\leq\delta|d(S)|,\qquad
 \left|\widehat y-v(\mathcal M)\right|
 \leq\delta\sum_{\varnothing\neq S\subseteq\mathcal M}|d(S)|.
\]

\textbf{Proof.} Each scale factor has the form \(1+\delta\tanh(g_S^\pm)\), where \(g_S^\pm\) is the corresponding output of the calibration network. Both factors therefore lie in \((1-\delta,1+\delta)\) and are strictly positive. For \(d(S)>0\), only the positive branch is active and \(c(S)=\mu_S^+d(S)\). For \(d(S)<0\), only the negative branch is active and \(c(S)=\mu_S^-d(S)\). In either case, multiplying by the active factor preserves the sign and changes the magnitude by less than \(\delta|d(S)|\). When \(d(S)=0\), both rectified terms vanish, so the first bound holds with equality.

By M\"obius reconstruction, \(v(\mathcal M)=b_0+\sum_{S\neq\varnothing} d(S)\). Subtracting this expression from the calibrated prediction cancels the baseline. Applying the triangle inequality gives
\[
 \left|\widehat y-v(\mathcal M)\right|
 =\left|\sum_{S\neq\varnothing}(c(S)-d(S))\right|
 \leq\sum_{S\neq\varnothing}|c(S)-d(S)|
 \leq\delta\sum_{S\neq\varnothing}|d(S)|.
\]
With zero initialization of the output layer, both factors start at one. The initial prediction therefore equals the full-coalition estimate. The bound depends on absolute dividend magnitudes, so even a small net score can admit a substantial change when large contributions cancel.

\clearpage
\section{Sensitivity Analysis}\label{app:sensitivity}
\begin{figure}[H]
\centering
	\includegraphics[width=0.59\textwidth]{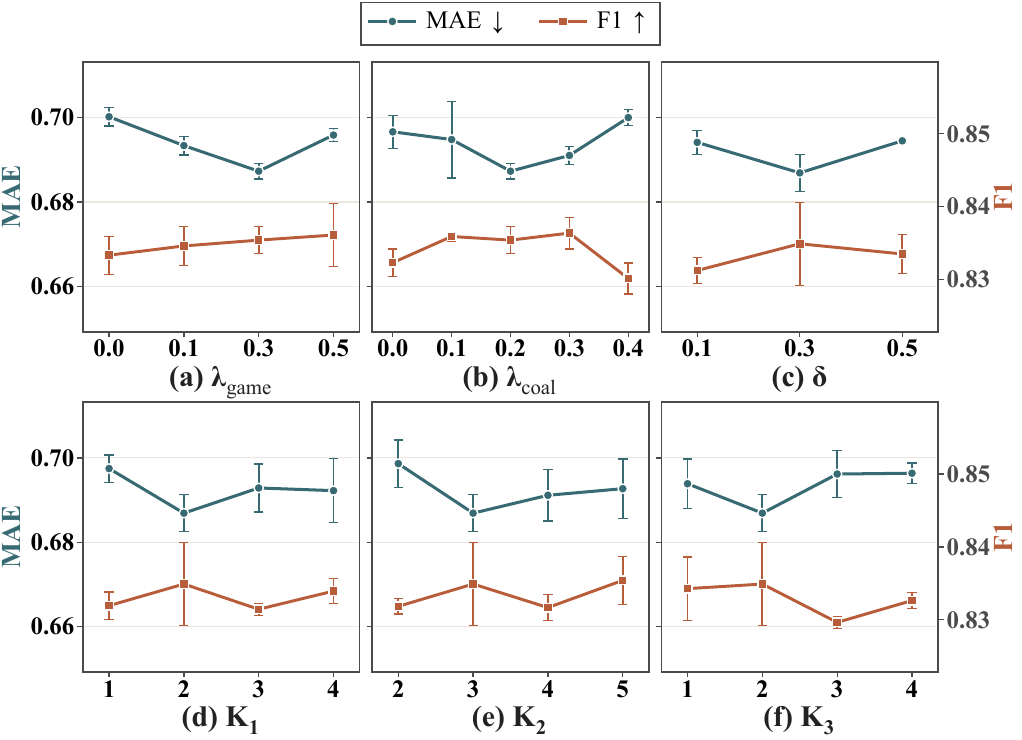}
	\caption{CMU-MOSI sensitivity of MAE and F1 to loss and calibration settings (top) and expert counts (bottom). Error bars show standard deviations over three seeds.}
	\label{fig:mosi_sensitivity}
\end{figure}

\textbf{CMU-MOSI.} Fig.~\ref{fig:mosi_sensitivity} shows that mean MAE reaches its minimum at \(\lambda_{\mathrm{game}}=0.3\), \(\lambda_{\mathrm{coal}}=0.2\), and \(\delta=0.3\) in the respective sweeps. The expert counts \((2,3,2)\) also minimize MAE in the three order-wise sweeps, although neighboring settings have overlapping error bars.

\begin{figure}[H]
\centering
	\includegraphics[width=0.59\textwidth]{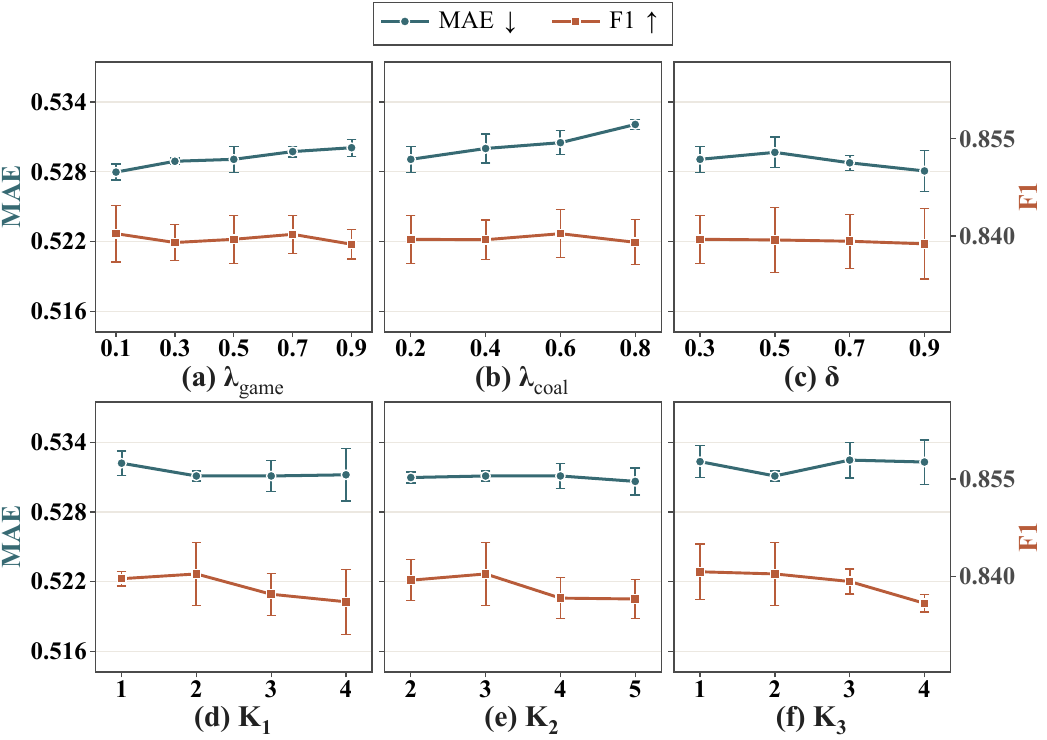}
	\caption{CMU-MOSEI sensitivity of MAE and F1 to loss and calibration settings (top) and expert counts (bottom). Error bars show standard deviations over three seeds.}
	\label{fig:mosei_sensitivity}
\end{figure}

\textbf{CMU-MOSEI.} In Fig.~\ref{fig:mosei_sensitivity}, mean MAE increases from 0.5280 to 0.5301 as \(\lambda_{\mathrm{game}}\) increases from 0.1 to 0.9. Changing \(K_2\) from two to five experts spans only 0.0005 MAE. The lowest mean MAE in this sweep occurs with five pairwise experts, while the released configuration uses three.

\textbf{CH-SIMS.} The calibration sweep in Fig.~\ref{fig:sims_parameter_sensitivity} fixes \(\lambda_{\mathrm{coal}}=0.7\), whereas the released configuration uses 0.5. The \(K_3\) sweep favors one tri-modal expert for MAE and two for F1.

\clearpage
\section{Additional Qualitative Cases}
\begin{figure}[H]
\centering
\includegraphics[width=0.965\linewidth]{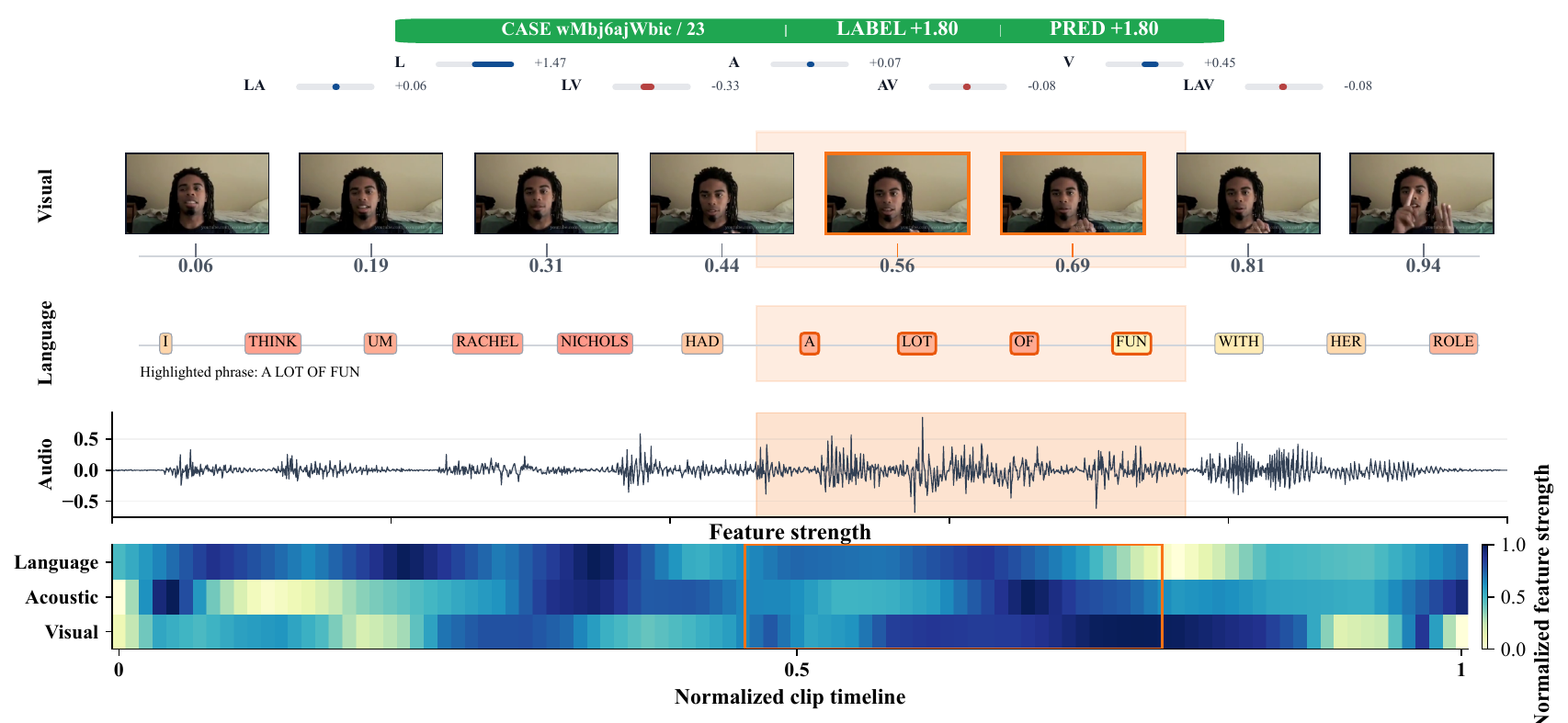}\par
\medskip
\includegraphics[width=0.965\linewidth]{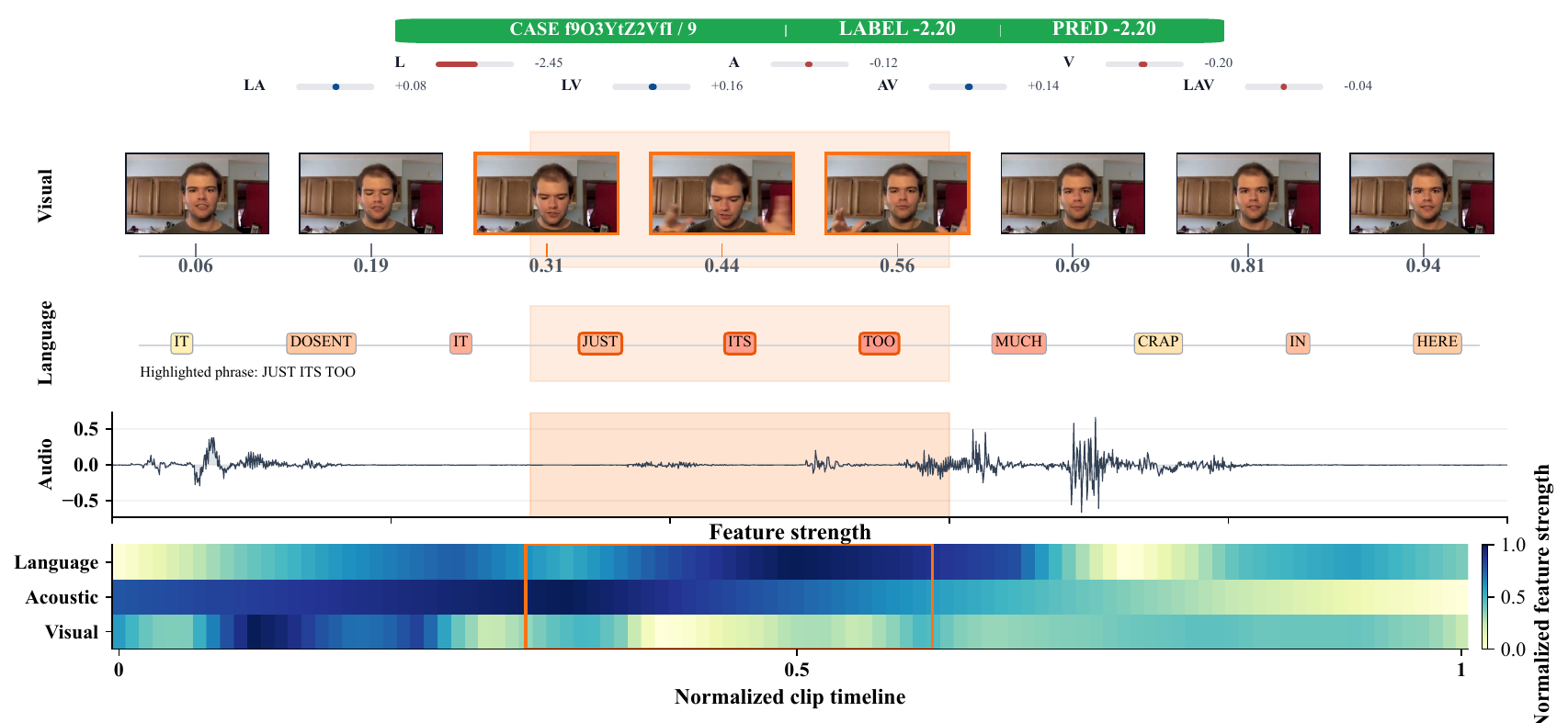}
\caption{Additional CMU-MOSI cases. The strips above the video frames show the signs and relative magnitudes of the raw Harsanyi dividends. The orange intervals use a sentiment lexicon and feature magnitudes to highlight portions of the clips. They do not represent learned temporal attributions.}
\label{fig:qualitative_cases}
\end{figure}

Fig.~\ref{fig:qualitative_cases} complements Fig.~\ref{fig:case_study} with two CMU-MOSI clips of opposite polarity. We selected them after evaluation from low-error predictions with the correct rounded class.

\textbf{Positive case (sample 581).} Language contributes the largest positive dividend (\(d_l=1.47\)), followed by the visual modality (\(d_v=0.45\)). Their interaction subtracts \(0.33\) from the additive estimate. The acoustic--visual and tri-modal terms each contribute another \(-0.08\). After calibration, the prediction and the label both round to \(+1.80\).

\textbf{Negative case (sample 215).} In the lower panel, all three singleton dividends are negative, with language contributing \(-2.45\). The three pairwise dividends are positive (\(+0.08\), \(+0.16\), and \(+0.14\)), offsetting part of the negative evidence. The tri-modal residual is \(-0.04\). The calibrated prediction and the label both round to \(-2.20\).

\end{document}